\documentclass{article}

\usepackage[preprint]{neurips_2026}
\usepackage{graphicx}

\usepackage[utf8]{inputenc} 
\usepackage[T1]{fontenc}    
\usepackage{hyperref}       
\usepackage{url}            
\usepackage{booktabs}       
\usepackage{amsfonts}       
\usepackage{nicefrac}       
\usepackage{microtype}      
\usepackage{xcolor}         
\usepackage{amsmath}

\title{PATCH: Patch Attacks, Transfer, Controls, and Hardening}

\author{%
  Nathanael Ren \\
  Pierre R. Lamond Department of Electrical \& Computer Engineering\\
  Duke University\\
  Durham, NC 27708 \\
  \texttt{nathanael.ren@duke.edu} \\
  \And
  Mathew Chu \\
  Pierre R. Lamond Department of Electrical \& Computer Engineering \\
  Durham, NC 27708 \\
  \texttt{mathew.chu@duke.edu} \\
}

\DeclareMathOperator{\rad}{rad}

\begin{document}

\maketitle

\begin{abstract}

Adversarial patches are a form of attack that changes a small portion of an image, which can cause a classifier to misclassify it. Prior work on printed patches motivates this study. We reproduce and extend patch attacks across architectures and defenses in digital experiments on CIFAR-10 and Imagenette. On CIFAR-10, untargeted patches reach $90\%$ attack success when patches are $16\times16$ px, and targeted patches jump from $\approx9\%$ at $5\times5$ to $\approx100\%$ at $16\times16$. On Imagenette, targeted transfer collapses to $\approx~0\%$ despite $100\%$ white-box success. Ensemble training favors VGG with inconsistent gains on held-out MobileNetV2. Against a fixed set of CIFAR-10 patches, random-patch augmentation cuts untargeted attack success from $30\%$ to $5\%$ versus plain retraining. 4-bit quantization performs almost identically to full precision, $2$-bit reduces targeted success from $35\%$ to $14\%$ at an 8.9-point clean-accuracy cost, and 95\% pruning with finetuning gives a similar trade-off. Rotation of the patch ($\frac{\pi}{4} \rad$) reduces targeted success (69\% to 6\%). On six matched runs, EoT retraining raises ASR at this angle from 7.8\% to 11.8\%.\end{abstract}

\section{Introduction}

Humans can manipulate deep classifiers to fail intentionally, via attacks. Early attacks crafted pixel-wise perturbations bounded in $\ell_p$ norm~\citep{madry2018towards}. Adversarial patches use a single localized pattern that can change predictions across images and placements~\citep{brown2017adversarial}. Prior work on printed patches motivates our digital study of patch transfer and defenses. We ask how patch size and attack objective affect source and transfer success, and which defenses reduce attack success while preserving clean accuracy.

We reproduce and extend patch attacks across datasets, architectures, and defenses. On CIFAR-10 we sweep untargeted patches over four sizes and targeted patches over all ten classes (two seeds each), evaluate transfer to VGG-11 and MobileNetV2 under matched placements with random-patch controls, and repeat the protocol on Imagenette with a ResNet-50 source. We then test joint ensemble training and transform-robust retraining, along with three defenses: patch-augmentation retraining, quantization finetuning, and sparsity with and without finetuning.

Four findings stand out. First, targeted patches exhibit a sharp size threshold, rising from $\approx9\%$ success at $5\times5$ to $\approx100\%$ at $16\times16$, while untargeted patches reach $90\%$ at $16\times16$. Second, transfer is asymmetric and dataset-dependent. On CIFAR-10 the strongest source target ranks fourth on both transfer models, and on Imagenette targeted transfer collapses to $\approx0\%$ despite $100\%$ white-box success. Third, against the fixed CIFAR-10 patches, patch-augmentation retraining reduces untargeted ASR from $30\%$ to $5\%$ versus plain retraining at similar clean accuracy. 4-bit quantization has little effect on ASR, while 2-bit quantization lowers targeted ASR at an 8.9-point clean-accuracy cost. At 95\% sparsity, finetuning also reduces targeted ASR at a clean-accuracy cost. Fourth, ensemble training improves VGG ASR but gives no consistent held-out gain, with gains concentrated on VGG-16 on Imagenette.

Our contributions are: (i) a fair-comparison protocol with named models, fixed held-out splits, and ASR denominators restricted to clean-correct images; (ii) the size-threshold and transfer-asymmetry measurements; (iii) a thorough survey of defense mechanisms with cost accounting, including replicated seeds; and (iv) the negative ensemble and sparsity results.

\section{Related Work}

\textbf{Adversarial examples and patches.} \cite{szegedy2014intriguing} showed imperceptible, pixel-level perturbations can fool classifiers. \cite{goodfellow2015explaining} and \cite{madry2018towards} formalized $\ell_p$-bounded white-box attack methods. \cite{brown2017adversarial} broke its key assumption with the adversarial patch: a localized, universal, printable pattern optimized as $\hat p=\arg\max_p \mathbb{E}[\log P(\hat y\mid A(p,x,l,t))]$ over images, locations, and transforms. Our CIFAR-10 and Imagenette sweeps are direct descendants of this objective; we add the size-threshold measurement, and per-class transfer analysis.

\textbf{Transferability and ensembles.} \cite{papernot2017practical} showed black-box attacks transfer across architectures; \cite{liu2017delving} improved it with ensemble optimization, and \cite{zou2023universal} demonstrated the same principle for LLM jailbreaks (joint optimization transferring to held-out models). Our ensemble experiments test the vision analogue.

\textbf{Robustness to transforms and Expectation-over-Transformation (EOT).} \cite{athalye2018synthesizing} formalized expectation-over-transformation for physical robustness. We adopt their evaluation (rotation/scale grids) and an EoT-lite retraining variant, and quantify the peak-vs-flatness tradeoff.

\textbf{Defenses: augmentation, quantization, sparsity.} Adversarial training \cite{madry2018towards} remains the standard; we test its patch-occlusion cousin and find it the most effective defense at comparable clean accuracy. Prior work disagrees on whether compression helps. Nixie documents memory pressure when multiple ML workloads share a consumer GPU~\citep{xu2026nixie}. PRISM studies the accuracy trade-offs of reducing vision-model memory through quantization and selective precision restoration~\citep{ren2026prism}. We also explore further pre- and post-training defense mechanisms (quantization, sparsity).

\section{Methodology}

\subsection{Patch optimization and evaluation protocol}

For each run, we learn one reusable patch against a frozen model and transfer it to additional models without adaptation. Untargeted patches maximize cross-entropy with the true label, pushing decisions away from the correct class, while targeted patches minimize cross-entropy with a chosen target.

\textbf{CIFAR-10 setup (32$\times$32 images, 45k/5k/10k train/val/test).}
We train untargeted patches at $3\times3$, $5\times5$, $7\times7$, and $16\times16$ with two seeds (42, 43), and targeted patches for each of the 10 classes per size per seed (80 runs). Patches are fit against ResNet-20 and evaluated without adaptation on ResNet-20, VGG-11-BN, and MobileNetV2-0.5$\times$. The 5k validation set is a \emph{train-split} validation set: it measures patch generalization to unseen images, not classifier model selection, since all classifiers arrive pretrained. Final numbers come from the held-out 10k test set. Table~\ref{tab:models} summarizes all models.

\begin{table}[t]
\centering
\caption{Models and datasets. Clean accuracy is top-1 on the eval split used for patches.}
\label{tab:models}
\begin{tabular}{lllll}
\hline
Model & Dataset & Input & Clean acc. & Role \\
\hline
ResNet-20 & CIFAR-10 & $32\times32$ & 92.59\% & Source \\
VGG-11-BN & CIFAR-10 & $32\times32$ & 92.78\% & Transfer target \\
MobileNetV2-0.5$\times$ & CIFAR-10 & $32\times32$ & 93.12\% & Transfer / held-out \\
ResNet-50 & Imagenette-320 & $224\times224$ & 86.27\% & Source \\
VGG-16 & Imagenette-320 & $224\times224$ & 82.01\% & Transfer target \\
MobileNetV2 & Imagenette-320 & $224\times224$ & 75.29\% & Transfer target \\
\hline
\end{tabular}
\end{table}

Patch training follows a fixed loop:
\begin{enumerate}
\item Freeze the classifier; initialize the patch from uniform noise.
\item Sample a training batch; draw one random integer location per image (seed stream $s+1$).
\item Paste the patch, forward pass, and compute loss (negative cross-entropy for untargeted, cross-entropy to target for targeted).
\item Step Adam on patch pixels only; clamp to $[0,1]$.
\item Validate on the disjoint 5k split (stream $s+2$); save the final-epoch checkpoint.
\end{enumerate}

Evaluation is a separate fixed procedure over the test set:
\begin{enumerate}
\item Load the saved patch and a fixed random-noise control of the same size.
\item Paste both at identical placements drawn from an independent stream (seed $s+3$), so patch and control see the same locations.
\item Record clean-correct images, patch-induced flips, and control-induced flips.
\item Compute ASRs with clean-correct denominators and report clean accuracy on the full evaluation split.
\end{enumerate}

We define, for each run:
\begin{equation}
\mathrm{ASR}_{\mathrm{untargeted}} =
\frac{\#\{\mathrm{clean\ correct\ and\ patched\ wrong}\}}{\#\{\mathrm{clean\ correct}\}}
\label{eq:asr-u}
\end{equation}
\begin{equation}
\mathrm{ASR}_{\mathrm{targeted}} =
\frac{\#\{\mathrm{clean\ correct},\ \mathrm{true}\ne\mathrm{target},\ \mathrm{pred}=\mathrm{target}\}}
{\#\{\mathrm{clean\ correct\ and\ true}\neq\mathrm{target}\}}
\label{eq:asr-t}
\end{equation}

The eligible count can differ by model and target.

\subsection{Imagenette adaptation}

We repeat the protocol on Imagenette-320~\citep{howard2019imagenette}, a 10-class subset of ImageNet (9469/3925 train/val, $224\times224$ center crops). The classifiers retain their 1000-class ImageNet outputs. Patch sizes $21\times21$, $35\times35$, $49\times49$, and $112\times112$ scale proportionally with input resolution ($32$ to $224$). Patches are fit against a ResNet-50 source and transfer to VGG-16 and MobileNetV2 with the same placement, control, and denominator rules as CIFAR-10. Training uses mixed precision with the first 1000 of the 3925 validation images as a monitor.

\subsection{Robustness and simplicity}

Transform robustness re-evaluates 24 vanilla CIFAR-10 patches on rotation ($0/15/30/45^{\circ}$) and scale ($0.75/1/1.25\times$) grids. To do this, we retrain six $7\times7$ patches with per-batch random rotation and scale. In addition, we train with changes to rotation and scaling, and test color bounding during and after training, with blur applied after training.

Our experiments fall under two different categories:
\begin{itemize}
\item \emph{Constrained training:} can patches learn under simplicity pressure?
\item \emph{Post-training simplification:} do learned patches need their fine detail?
\end{itemize}
The unconstrained setting reproduces the baseline patch bit-exactly, anchoring both halves.

\subsection{Defenses and ensembles}

Ensemble training maximizes the equal-mean cross-entropy over two frozen models (ResNet-20 and VGG-11 on CIFAR-10; ResNet-50 and VGG-16 on Imagenette) with the same splits, placements, and controls, and evaluates on held-out MobileNetV2 without adaptation. Both ensembles train for five epochs, with batch size 128 and learning rate 0.03 on CIFAR-10 and batch size 64 and learning rate 0.01 on Imagenette.

Defense models are trained under the recipes in Table~\ref{tab:defense} and all re-evaluated against the same 88 fixed CIFAR-10 patches (8 untargeted plus 80 targeted) through shared eval code:
\begin{enumerate}
\item Train, finetune, or prune the defense model per Table~\ref{tab:defense} and save the checkpoint.
\item Run the shared evaluator over the same 88 run directories, with identical placements and controls.
\item Emit before/after JSON (ASR before on source versus ASR after on the defended model).
\end{enumerate}

\begin{table}[t]
\centering
\caption{Defense training recipes. All are re-evaluated on the same 88 fixed patches.}
\label{tab:defense}
\small
\setlength{\tabcolsep}{4pt}
\begin{tabular}{lllll}
\hline
Defense & Init & Epochs & Key setting & Checkpoint \\
\hline
Retrain control & Random & 200 & No patch augmentation & 5k val, eval mode \\
Patch-aug & Random & 200 & Random patch $p=0.5$, sizes 3,5,7,16 & 5k val, eval mode \\
Quant-4 & Pretrained & 20 & STE 4-bit, lr 0.002, bs 256 & 5k val (saturates $\sim$99\%) \\
Quant-2 & Pretrained & 20 & STE 2-bit, lr 0.002, bs 256 & 5k val \\
Prune-only & Pretrained & 0 & Global magnitude 50/80/90/95\% & No finetune \\
Prune+FT & Pruned & 20 & Masked finetune & Best val \\
\hline
\end{tabular}
\end{table}

\section{Experiments and Results}
\label{sec:exp}

\subsection{Size threshold on the source model}
\label{sec:exp-size}

\begin{figure}[t]
\centering
\includegraphics[width=0.74\columnwidth]{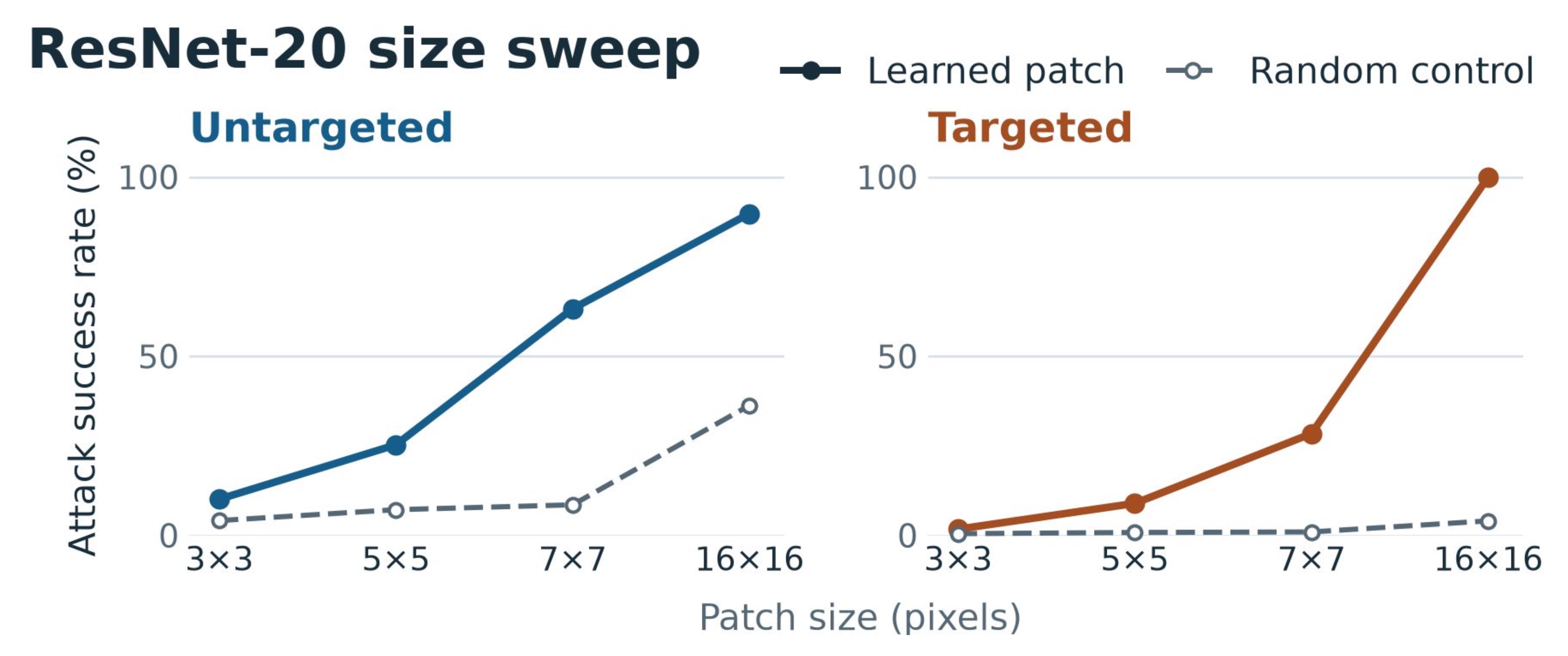}
\caption{ResNet-20 size sweep: learned patch vs.\ random control (untargeted left, targeted right).}
\label{fig:size}
\end{figure}

Figure~\ref{fig:size} shows the ResNet-20 size sweep with learned patch versus matched random control. Untargeted ASR rises monotonically with size and stays well above our control. Specifically at $16\times16$, the random control flips over a third of clean-correct predictions (36.24\% control vs.\ 89.75\% attack). Targeted ASR shows a sharp threshold rather than a gradual rise (1.72\% at $3\times3$, 8.91\% at $5\times5$, 28.38\% at $7\times7$, 99.97\% at $16\times16$). A $5\times5$ patch ($\sim$2.4\% of pixels) exceeds its 0.79\% targeted control while a $16\times16$ patch (25\% of pixels) steers it almost anywhere.

The threshold is class-dependent. At $7\times7$, per-target means span an order of magnitude from 4\% (horse) to 71\% (dog); Section~\ref{sec:exp-transfer} shows this ranking does not predict transfer.

On Imagenette, the same shape holds with a non-monotonic middle (untargeted 49px ASR dips to 39.04\% between 62.77\% at 35px and 100.00\% at 112px). From 35px to 49px, seed 42 rises from 48.49\% to 54.81\%, while seed 43 falls from 77.05\% to 23.27\%. Targeted ASR is at 1.90\%, 16.09\%, 47.93\%, and 99.96\%, at $21\times21$, $35\times35$, $49\times49$, and $112\times112$, respectively.

\subsection{Transfer across architectures}
\label{sec:exp-transfer}

\begin{figure}[t]
\centering
\includegraphics[width=0.74\columnwidth]{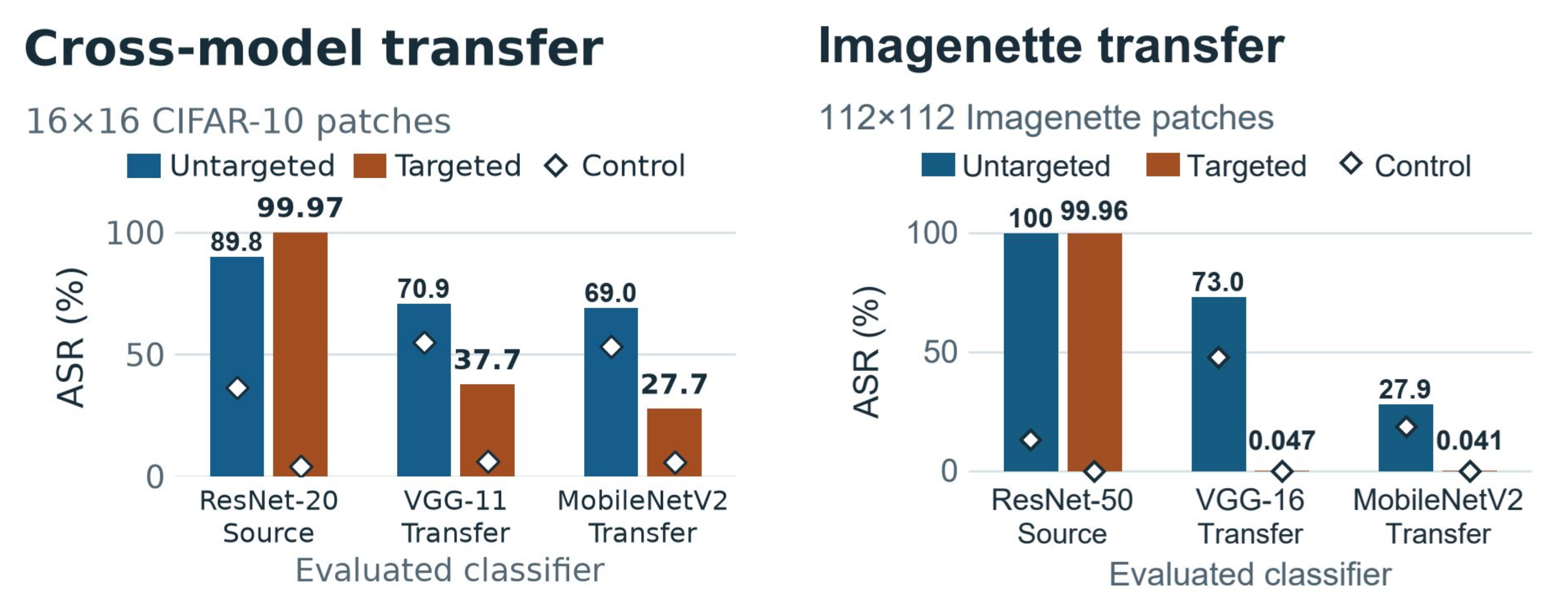}
\caption{Cross-model transfer at $16\times16$ CIFAR-10 (left) and $112\times112$ Imagenette (right).}
\label{fig:transfer}
\end{figure}

Figure~\ref{fig:transfer} reports transfer without adaptation at the largest patches ($16\times16$ CIFAR-10, $112\times112$ Imagenette). 

Looking at smaller sizes, targeted transfer is below source on CIFAR-10 (at $7\times7$: 12.78\% to VGG-11, 4.11\% to MobileNetV2 vs.\ 28.38\% source; at $16\times16$: 37.71\%, 27.67\% vs.\ 99.97\%). At $16\times16$, targeted controls are 6.07\% and 5.93\%, respectively. Untargeted transfer also exceeds control at this size.

Next, we observe that the per-target ranking differs from the source ranking. The strongest source target at $7\times7$, dog (70.67\%), ranks fourth on VGG-11 (18.10\%) and MobileNetV2 (5.35\%), while airplane (31.3\%), cat (27.4\%), and bird (24.4\%) transfer best to VGG-11.

On Imagenette, we observe the same pattern. Targeted transfer is $\approx$0\% on both models at every size over 80 runs each, despite up to 100\% white-box success. Untargeted transfer performance is modest (at 112px, 73.0\% VGG-16, 27.9\% MobileNetV2; at 49px, performance is approximately the same as control).

\paragraph{Ensemble training.} Optimizing ResNet-20+VGG-11 together raises the mean VGG-11 ASR from 33.28\% to 61.29\%, while ResNet-20 ASR falls from 63.23\% to 26.77\%. On Imagenette, joint training reaches 100.00\% on VGG-16 while ResNet-50 falls to $\sim$6\% and MobileNetV2 is approximately the same as our control. Held-out CIFAR-10 ASR rises for one seed and falls for the other.

\begin{figure}[t]
\centering
\includegraphics[width=0.74\columnwidth]{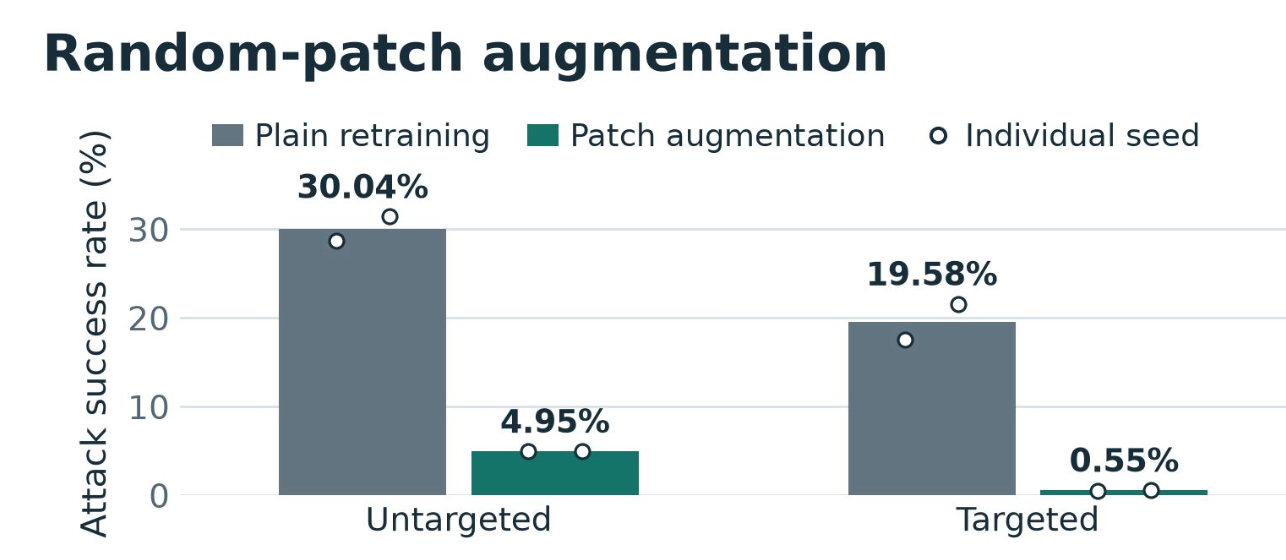}
\caption{Patch augmentation vs.\ plain retraining (means plus seed dots).}
\label{fig:augment}
\end{figure}

\subsection{Defenses}
\label{sec:exp-defense}

\begin{figure}[t]
\centering
\includegraphics[width=0.74\columnwidth]{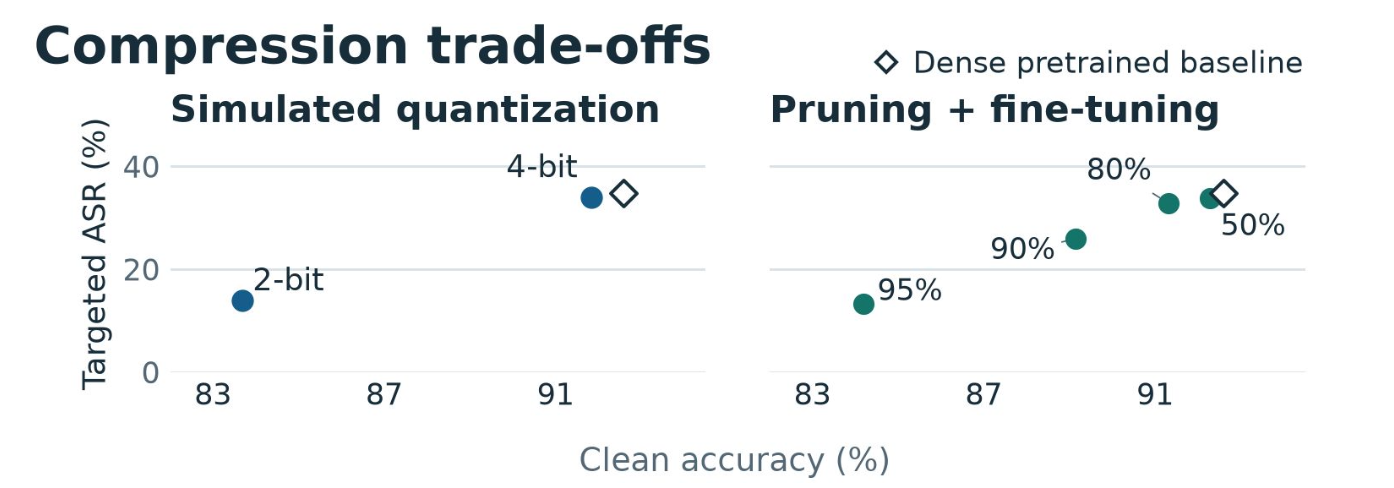}
\caption{Compression trade-offs: quantization and pruning+finetuning vs.\ dense baseline.}
\label{fig:compress}
\end{figure}

Patch augmentation cuts ASR across both seeds (Fig.~\ref{fig:augment}). Across the full 88-run evals, we observe untargeted drop from 30.04\% to 4.95\% and targeted from 19.58\% to 0.55\% versus plain retraining. Mean clean accuracy rises from 91.82\% to 92.27\%.

In figure~\ref{fig:compress}, we analyze the impacts of compression. Four-bit quantization is very similar to the baseline and defends very little, while 2-bit drops to 13.95\% targeted ASR (32.91\% untargeted) at the cost of 8.90 points in raw accuracy. Generally, magnitude pruning preserves attacks, and masked finetuning recovers both accuracy and ASR (up to 92.29\% clean with near-dense ASR). At 95\% sparsity after finetuning, targeted ASR falls to 13.34\% at 84.20\% clean accuracy.

\begin{figure}[!htbp]
\centering
\includegraphics[width=0.7\columnwidth]{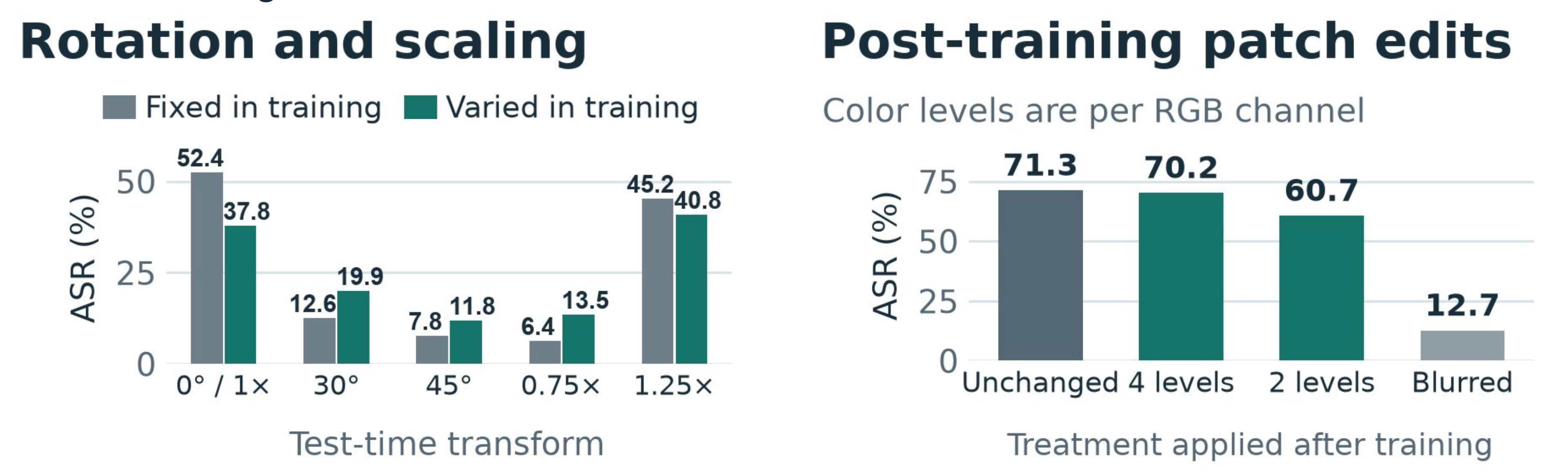}
\caption{Rotation/scale (left) and post-training edits (right).}
\label{fig:transform}
\end{figure}

\subsection{Robustness and Simplicity}
\label{sec:exp-robust}

Varied (EoT-lite) training both raises the floor but lowers the ceiling. At identity, fixed training leads (52.4\% vs.\ 37.8\%), but varied training wins at every off-identity transform except $1.25\times$ (Fig.~\ref{fig:transform}). Across the 16 vanilla targeted runs, rotating the patch itself by up to $45^{\circ}$ destroys targeted ASR (68.72\% to 6.04\%); $0.75\times$ scaling results in similarly poor performance.

Figure~\ref{fig:transform} shows the CIFAR-10 post-training edits. Four levels per RGB channel give very similar performance to full depth. Having only two levels per channel drops performance to $\approx60\%$, and blur drops performance to 12.7\%. On Imagenette, ASR is 74.78\% unchanged, 66.19\% at four levels, 16.46\% at two levels, and 6.65\% after blur.

In 48 constrained-training runs, $16\times16$ source ASR stays near 95--96\%. Across both sizes, targeted VGG-11 transfer for dog and horse is 8.46\% unconstrained, 22.98/18.89\% with total-variation weights 1/3, and 1.62/3.41\% with two/four levels per channel.

\section{Conclusion}

Patch effectiveness is governed first by size: targeted ASR jumps from $\approx$9\% at $5\times5$ to $\approx$100\% at $16\times16$, while untargeted ASR reaches 90\% at $16\times16$. Transfer is partial and asymmetric on CIFAR-10 --- the strongest source target ranks fourth on both transfer models --- and collapses for targeted attacks on Imagenette ($\approx$0\%), where ensembles also collapse onto a single model. Against the fixed CIFAR-10 patches, random-patch augmentation gives the largest reduction (30.04\%$\to$4.95\% untargeted, 19.58\%$\to$0.55\% targeted) at similar clean accuracy; 4-bit quantization changes ASR little, while 2-bit quantization and 95\% pruning with finetuning lower targeted ASR at steep clean-accuracy cost. Transform robustness follows the standard peak-flatness tradeoff. Our protocol, with named models, fixed splits, and clean-correct denominators, makes these comparisons fair; future work should test adaptive attackers against the augmentation defense.

Code Repo: \href{https://github.com/ChuChuCodes0414/aversarial_patch}{https://github.com/ChuChuCodes0414/aversarial\_patch}

\newpage

\bibliographystyle{plainnat}
\bibliography{references}

\end{document}